\documentclass[10pt,twocolumn,letterpaper]{article}

\usepackage[margin=0.75in]{geometry}
\usepackage[T1]{fontenc}
\usepackage{times}
\usepackage{amsmath}
\usepackage{amssymb}
\usepackage{graphicx}
\usepackage{array}
\usepackage{multirow}
\usepackage{xcolor}
\usepackage{colortbl}
\usepackage{booktabs}
\usepackage{algorithm}
\usepackage{algorithmic}
\usepackage[numbers,sort&compress]{natbib}

\definecolor{bestgreen}{RGB}{184,222,165}
\definecolor{secondgreen}{RGB}{231,242,222}

\definecolor{linkblue}{rgb}{0.21,0.49,0.74}
\usepackage[
    breaklinks=true,
    colorlinks=true,
    allcolors=linkblue
]{hyperref}

\title{Adaptive Fast-Slow UAV Navigation
with Scene Complexity Awareness}

\author{
    Feinan Cheng$^{1}$,
    Dongliang Xu$^{1,*}$,
    Tang Xuehan$^{1}$,
    Ang Liu$^{2}$,
    Tianyu Wang$^{3}$,
    Yue Yao$^{1,*}$\\[8pt]
    \normalsize $^{1}$Shandong University\\[2pt]
    \normalsize $^{2}$China University of Petroleum (East China)\\[2pt]
    \normalsize $^{3}$Mohamed bin Zayed University of Artificial Intelligence
}

\date{}

\begin{document}

\maketitle








\begin{abstract}

Recent Unmanned Aerial Vehicle (UAV) Vision-Language Navigation (VLN) methods increasingly rely on complex Vision-Language Model (VLM) reasoning pipelines to improve navigation reliability. However, not every navigation decision requires such extensive reasoning. Applying these pipelines uniformly across all decision steps introduces unnecessary latency and computational overhead. Balancing UAV flight speed and VLM reasoning quality therefore remains a critical yet underexplored challenge in UAV-VLN. To address this, we propose a fast-slow navigation framework that separates high-level waypoint decision-making from low-level flight execution. Specifically, at each navigation decision step, the slow system generates an intermediate waypoint and dynamically adjusts its VLM reasoning budget according to the difficulty of the current navigation state. The fast system then performs waypoint-to-waypoint motion planning, converting the selected waypoint into a safe and executable trajectory. To further coordinate the fast and slow systems, we introduce a scene complexity score that estimates the difficulty of the current navigation decision. Experimental results show that, compared with a conventional slow-system baseline that performs full reasoning at every navigation decision step, our method reduces the average VLM reasoning time by 49.4\% and the flight time by 65.2\%. Furthermore, compared with representative state-of-the-art methods, our approach achieves 2.57$\times$ the flight speed without compromising the navigation success rate.

\end{abstract}


\section{Introduction}

In Vision-and-Language Navigation (VLN), an embodied agent navigates to a target by interpreting natural-language instructions and visual observations \cite{anderson2018r2r,krantz2020vlnce}. In recent years, VLN research has expanded from indoor navigation on predefined connectivity graphs to continuous environments that require realistic motion planning and low-level control \cite{krantz2020vlnce,1,wang2025traveluav}. We refer to VLN for unmanned aerial vehicles (UAVs) as UAV-VLN. In each task, the UAV receives a single natural-language instruction at the outset and uses its onboard visual observations to reach the described target; the instruction remains fixed throughout navigation. Because UAVs operate over large three-dimensional spaces, UAV-VLN tasks are typically long-range and involve target identification and search, three-dimensional route selection, local obstacle avoidance, and continuous flight control \cite{1,fan2023avdn,wang2025traveluav}. To identify targets and select routes, most UAV-VLN methods use vision-language models (VLMs) to jointly interpret multi-view observations and language instructions and generate an intermediate waypoint for the next flight segment \cite{1,wang2025traveluav,4,5,6,9,cheng2026tts}. Some methods use parallel exploration, serial refinement, and multi-round reasoning to improve the reliability of navigation decisions \cite{cheng2026tts}. However, these complex reasoning pipelines can substantially increase decision-making time.

\begin{figure}[t]
    \centering
    \includegraphics[width=\linewidth]{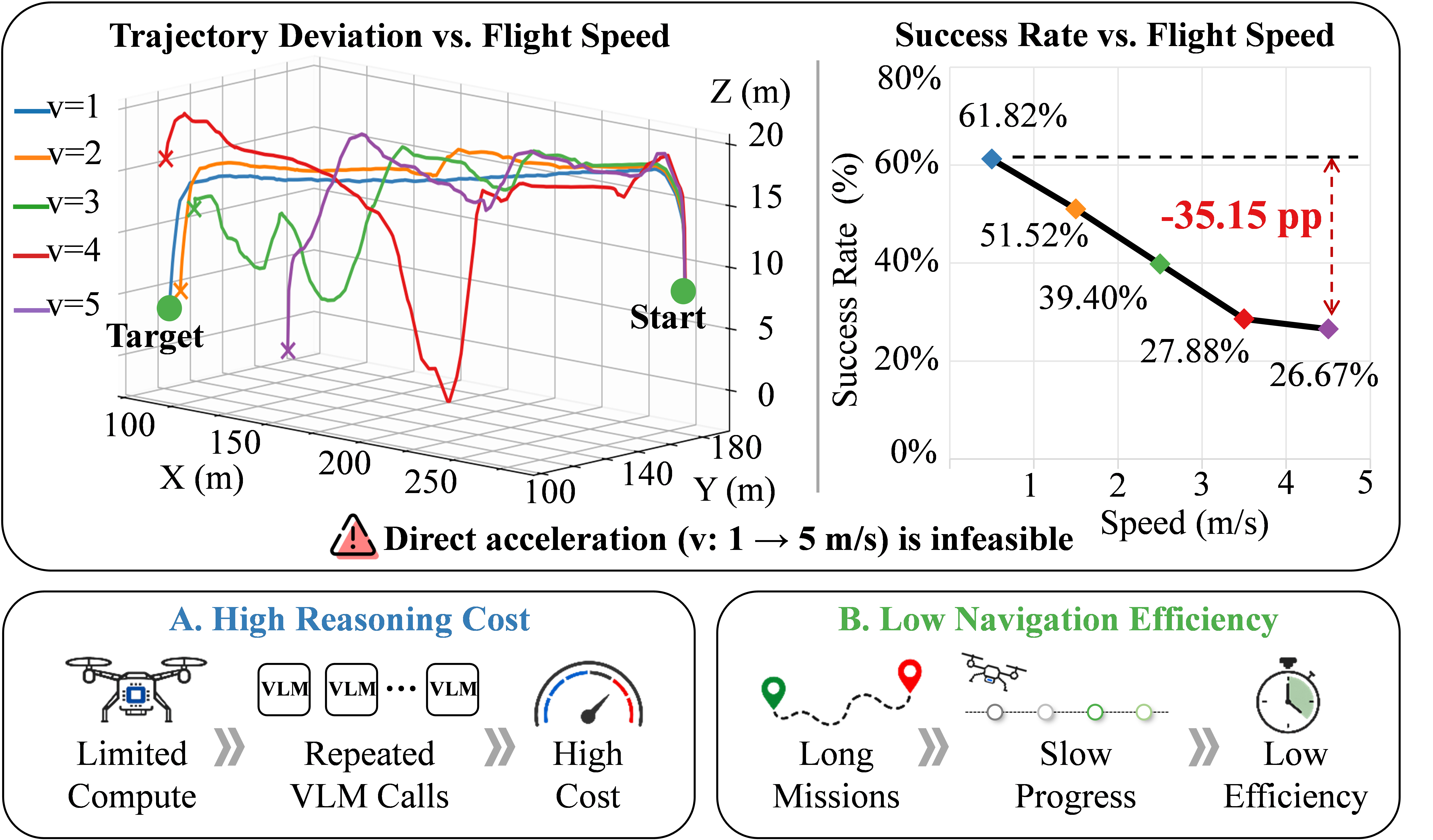}
    \vspace{-0.5cm}
    \caption{Motivation of our method. Simply increasing the flight speed with the existing state-of-the-art navigation method (\emph{i.e.,} TravelUAV~\cite{wang2025traveluav}) will lead to significant trajectory fluctuations and lower navigation accuracy. An increase in the number of VLM calls also introduces unnecessary latency and computational overhead. Thus, in this paper, we introduce an efficient framework that connects high-level reasoning with low-level motion planning via intermediate waypoints.}
    \label{fig:motivation}
    \vspace{-1.5em}
\end{figure}

However, the complexity of navigation decisions varies across different scenes, making extensive VLM reasoning unnecessary in simpler scenarios. Uniformly applying such reasoning leads to excessive computational overhead and increased navigation latency. For methods including \cite{wang2025traveluav,cheng2026tts}, they do not fully consider how the difficulty of the current navigation state changes during flight. During a long-range task, UAVs may pass through open areas, regions near buildings, narrow passages, and target-dense areas, where the environmental structure and direction-selection difficulty may differ considerably across navigation decision steps. When the scene structure is clear and the forward direction is easy to determine, one VLM call is often sufficient to generate a reliable intermediate waypoint, while additional candidate generation may introduce unnecessary computational overhead. In contrast, when occlusion is severe, the space is crowded, or the direction is difficult to determine, a fixed reasoning budget may be insufficient for reliable decision-making. However, how to dynamically allocate the VLM reasoning budget according to the actual difficulty of the current navigation state remains underexplored. Therefore, simple navigation states should avoid redundant reasoning, while difficult states should receive more decision support. This balance is important for improving UAV-VLN efficiency without weakening the navigation decision-making capability of the VLM.

Furthermore, efficient long-range navigation also depends on how quickly the UAV executes each generated waypoint. Simply raising the speed limit is not sufficient, \emph{i.e.,}, in TravelUAV, it produces larger trajectory deviations and reduces navigation success, as shown in Fig.~\ref{fig:motivation}. This observation motivates a low-level motion planner that improves waypoint-execution efficiency while maintaining flight reliability.

To address these issues, we propose Thunderbird, a scene-complexity-aware fast-slow framework for UAV-VLN. At each navigation decision step, the slow system generates an intermediate waypoint using a VLM reasoning budget adapted to the difficulty of the current state, while the fast system plans and executes a continuous trajectory to that waypoint. We introduce OVL, named after its three components: Object Overlap, View Count Variation, and Large Object Count. This scene-complexity score jointly regulates the reasoning budget and flight speed, allowing Thunderbird to reduce decision-making time and improve flight efficiency without sacrificing navigation reliability.

In summary, our main contributions are as follows:
\begin{itemize}

    \item We propose Thunderbird, a fast-slow navigation framework that connects high-level reasoning with low-level motion planning via intermediate waypoints. To the best of our knowledge, this is the first work to explicitly consider the trade-off between UAV flight speed and reasoning quality.

    \item We introduce the OVL scene complexity score, which dynamically adjusts the VLM reasoning budget and flight speed according to the current navigation state.

    \item We conduct closed-loop evaluations on TravelUAV, demonstrating competitive navigation performance, increased flight speed, and reduced VLM inference time.
\end{itemize}

\section{Related work}
\subsection{UAV motion planning}
UAV motion planning seeks safe, dynamically feasible trajectories under strict real-time constraints. Sampling-based and polynomial methods construct collision-free, smooth paths, represented by RRT* \cite{11} and minimum-snap \cite{12}. Online optimizers such as EGO-Planner \cite{13} enable rapid replanning in unknown environments, while chance-constrained MPC \cite{15} handles uncertainty from dynamic obstacles. Recent learning-based approaches further use reinforcement learning \cite{14}, perception-aware objectives \cite{16}, and world models \cite{17} to improve time optimality and adaptability. Since these methods generally adopt fixed planning strategies, Thunderbird uses scene complexity to regulate both VLM reasoning effort and flight speed.

\subsection{UAV vision-language navigation}
UAV-VLN extends motion planning by grounding language instructions in onboard visual observations for task-oriented 3D navigation. Data-centric works, including AerialVLN \cite{1}, OpenFly \cite{4}, and AirNav \cite{8}, improve the scale and realism of training and evaluation. Reasoning-oriented methods such as CityNavAgent \cite{5}, GeoNav \cite{6}, and LookasideVLN \cite{9} support long-horizon navigation through hierarchical planning, structured spatial memory, and directional modeling. SkyVLN \cite{7} and ImagineUAV \cite{10} further connect semantic decisions with executable trajectories through MPC or world-action modeling. However, most systems use fixed model-invocation and control pipelines. Thunderbird instead adapts high-level reasoning and low-level planning according to scene complexity.

\subsection{Scene complexity measurement and estimation}
Scene complexity measurement converts structural, dynamic, and visual factors into comparable difficulty estimates. Navigation-oriented methods evaluate obstacle layout and traversability: BARN \cite{20} and DynaBARN \cite{21} define static and dynamic difficulty benchmarks, while Stratton et al. \cite{22} relate density, passage width, and crowd motion to navigation performance. Risk-oriented approaches model interactions explicitly; Yu et al. \cite{23} combine RSS with information entropy, and SOTIF Entropy \cite{24} jointly captures collision risk and perception uncertainty. Image-based methods estimate visual complexity directly, with ICNet \cite{25}, DSP \cite{26}, and Guo et al. \cite{27} targeting perceptual scoring, aerial scenes, and localized complexity. As existing metrics are rarely linked to planner selection, Thunderbird uses scene complexity to schedule its fast--slow navigation framework.

\begin{figure*}[t]
    \centering
    \includegraphics[width=\linewidth]{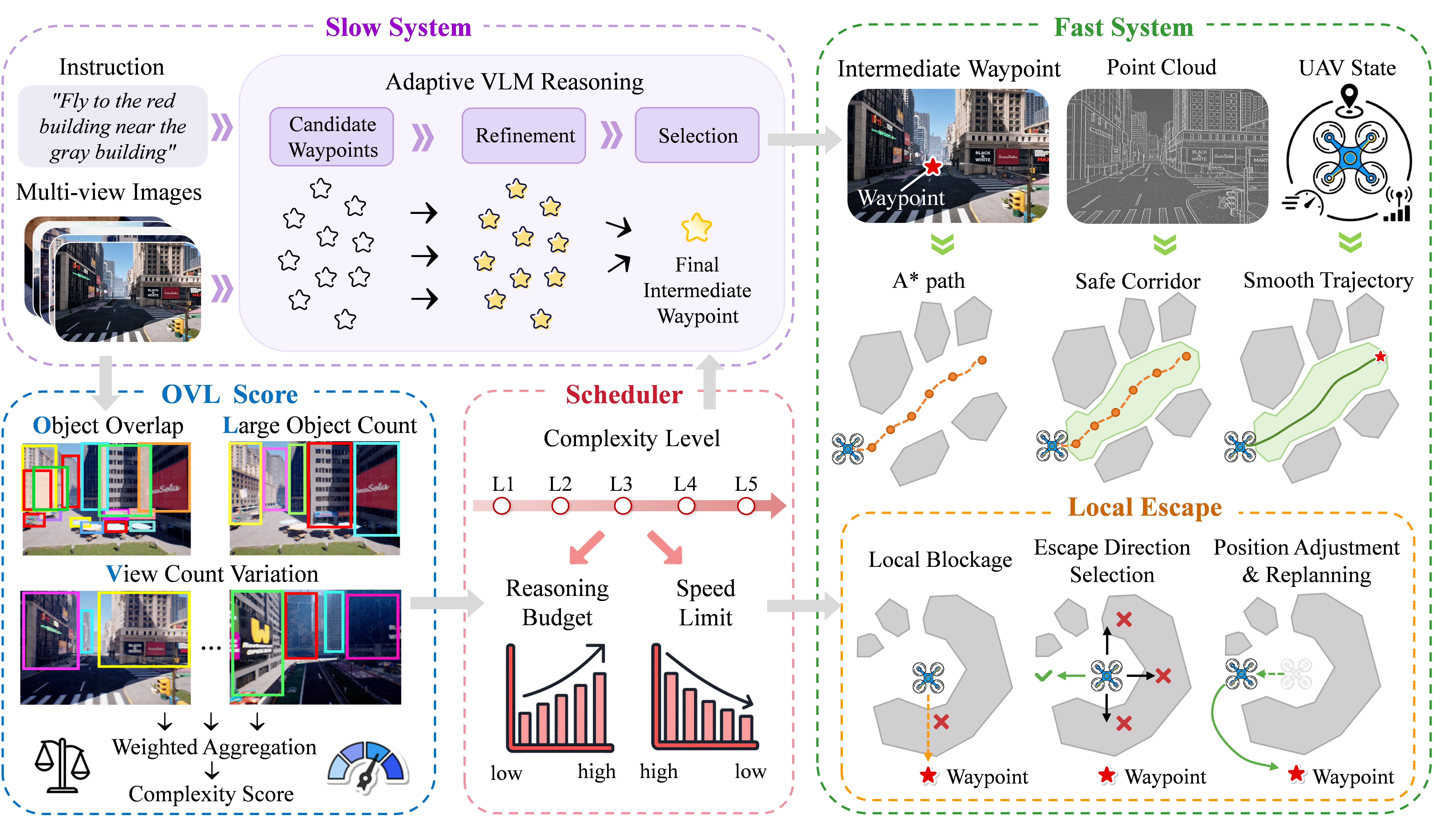}
    \vspace{-0.7cm}
    \caption{Overall framework of Thunderbird. The slow system generates an intermediate waypoint from the instruction and multi-view images through an adaptive VLM reasoning budget, while the fast system converts it into a safe trajectory using the point cloud and UAV state. The Local Escape module handles planning failures. OVL estimates scene complexity from Object Overlap, View Count Variation, and Large Object Count, and accordingly adjusts the reasoning budget and speed limit.}
    \vspace{-0.2cm}
    \label{fig:method}
\end{figure*}

\section{Method}
\subsection{Fast--slow navigation framework}
We propose Thunderbird, a fast--slow collaborative framework for UAV-VLN with scene complexity awareness. As shown in Fig.~\ref{fig:method}, Thunderbird divides the navigation task into high-level navigation decision-making and low-level flight execution. The slow system performs high-level navigation decision-making, while the fast system handles low-level flight execution. The slow system interprets instructions and multi-view images. 

\subsubsection{Slow system: high-level navigation reasoning}

As the high-level navigation decision module of Thunderbird, the slow system generates an intermediate waypoint based on the task instruction and the current environment. We use the publicly released pretrained model from TravelUAV \cite{wang2025traveluav} as the base navigation model. The model adopts Vicuna-7B \cite{zheng2023llmjudge} as the language backbone and uses EVA-CLIP \cite{sun2023evaclip} to extract multi-view image features. A Q-Former \cite{li2023blip2} then maps the visual features into the language representation space. The visual features and task instruction are jointly fed into the multimodal language model to represent task semantics, environmental information, and their spatial relationships.

Each task provides a single instruction \(Q\), which remains fixed throughout navigation. At navigation decision step \(t\), the slow system combines \(Q\) with the current multi-view images \(I_t\). Existing work employs test-time scaling (TTS) to improve navigation decision quality through multi-round reasoning \cite{cheng2026tts}, but typically uses a fixed TTS budget at every decision step. Thunderbird instead first evaluates the complexity \(C_t\) of the local scene from \(I_t\). It then determines the number of VLM calls \(n_t\), and hence the TTS budget, as a function of \(C_t\):

\begin{equation}
n_t=h(C_t).
\label{eq:vlm_budget}
\end{equation}

Under this budget, the slow system generates candidate intermediate waypoints, refines them, and selects the final result. The exact definition of \(C_t\) and the associated TTS-budget allocation strategy are detailed in a later subsection. The resulting intermediate waypoint at the current decision step is formulated as

\begin{equation}
w_t=S\left(Q,I_t,n_t\right),
\label{eq:waypoint}
\end{equation}
where \(S(\cdot)\) denotes the test-time scaling process of the slow system, and \(w_t\) is the final intermediate waypoint. This waypoint is then passed to the fast system as the target for local motion planning and flight control.

For scenes with clear environmental structures and unambiguous navigation directions, Thunderbird uses fewer VLM calls to reduce unnecessary inference overhead.

\subsubsection{Fast system: low-level motion planning}
As the low-level motion planning module of Thunderbird, the fast system generates safe and dynamically feasible flight trajectories \cite{ren2025super}. It uses the intermediate waypoint from the slow system and real-time local observations. The planner receives the real-time point cloud and the UAV motion state. It then updates the local occupancy representation and generates a collision-free trajectory from the current position to the intermediate waypoint.

During the navigation decision step \(t\) of the slow system, the fast system performs multiple local planning cycles for the intermediate waypoint \(w_t\). Let \(P_{t,j}\) denote the point cloud observation at planning cycle \(j\), and let \(x_{t,j}\) denote the UAV motion state. The continuous flight trajectory generated by the fast system is expressed as

\begin{equation}
T_{t,j}=F\left(w_t,P_{t,j},x_{t,j}\right) ,
\label{eq:trajectory}
\end{equation}
where \(F(\cdot)\) denotes the local environment modeling and motion planning process. \(T_{t,j}\) denotes the continuous flight trajectory generated at planning cycle \(j\) during navigation decision step \(t\).

The fast system updates the local occupancy map from the point cloud and uses the current UAV position as the start and the intermediate waypoint from the slow system as the goal. It then searches for a collision-free A* path, constructs safe flight corridors along the path, and generates a smooth trajectory subject to the UAV velocity and acceleration constraints \cite{ren2025super}. The resulting position, velocity, and acceleration commands are sent to the low-level controller. Meanwhile, the Scheduler adjusts the flight speed limit according to the OVL complexity level.

When local obstacles cause consecutive planning failures, the Local Escape module temporarily adjusts the UAV position through a safe backward, lateral, or upward movement while retaining the original intermediate waypoint. The fast system then resumes local planning. If neither local replanning nor safe escape produces a feasible trajectory before the time limit, the task terminates due to a timeout. 


The fast system first builds a three-dimensional local occupancy grid map from the real-time point cloud. The map converts discrete three-dimensional measurements into a spatial representation for collision checking and path search. The UAV has a finite body size. If it is treated as a point during planning, a path may pass too close to an obstacle even without intersecting it. Therefore, the system inflates the obstacles in the map according to the UAV size and a predefined safety distance. This step reserves sufficient safety clearance for actual flight.

In the inflated local map, the system uses the current UAV position as the start and the stage subgoal waypoint from the slow system as the goal. It then uses the A* algorithm to search for a collision-free path. The A* path consists of discrete path points. It represents a feasible route to the target but cannot directly satisfy the requirements of smooth UAV flight. Therefore, the system uses CIRI to construct safe flight corridors along the A* path. The discrete path is first divided into several consecutive path segments. Each path segment is then expanded into the surrounding free space. The expansion continues until the segment approaches the boundaries of the inflated obstacles. This process forms a set of connected safe flight corridors that do not intersect obstacles.

Within the safe flight corridors, the system further generates a smooth and continuous flight trajectory. It also considers the velocity and acceleration constraints of the UAV. The resulting position, velocity, and acceleration commands are then sent to the low-level controller. The flight speed limit is dynamically adjusted according to the current scene complexity. As the point-cloud observations and UAV motion state are continuously updated, the fast system repeats four operations: map updating, A* path search, safe flight corridor construction, and continuous trajectory generation. It can therefore adjust the flight trajectory in time and avoid newly observed obstacles.

\paragraph{Local Escape}

To handle consecutive local planning failures, we introduce the Local Escape module. In this case, the system retains the original stage subgoal waypoint. It then attempts to adjust the UAV position through short backward, lateral, or upward movements. The Local Escape module first uses the local occupancy map to remove candidate directions with collision risks. It then evaluates the remaining directions using a combined score. Further implementation details are provided in the supplementary material.

\subsection{Scene complexity measure}

\subsubsection{OVL complexity metric}
During flight, the UAV can obtain visual information from multiple directions at the same time. Compared with a single view, multi-view images provide more information about the environment. They reflect both the object density within each view and the environmental differences across directions. As suggested by its name, OVL comprises three measures: Object Overlap, View Count Variation, and Large Object Count, denoted by \(O_t\), \(V_t\), and \(L_t\), respectively.

At navigation decision step t, the system first uses Grounding DINO \cite{liu2024groundingdino} to detect objects in the RGB images from five views. Duplicate detections of the same object may lead to an overestimated complexity score. Therefore, the system removes detection boxes with highly similar class descriptions, locations, and scales. It retains genuine spatial overlap between different objects. After filtering, let \(m_{t,k}\) be the number of objects in view k, where \(k \in \{1,\ldots,5\}\).

$O_t$ measures the crowding of the current visual scene. For detection box $b_{t,k,r}$ in view $k$, we first calculate the ratio between its overlap with other detection boxes in the same view and its own area:

\begin{equation}
o_{t,k,r}=\min\left(
\frac{
\sum_{u\neq r}
\left|b_{t,k,r}\cap b_{t,k,u}\right|
}{
\left|b_{t,k,r}\right|
},1
\right).
\label{eq:overlap_ratio}
\end{equation}
Here, $b_{t,k,r}$ is detection box $r$ in view $k$ at navigation decision step $t$. $u$ refers to another detection box in the same view. $\left|b_{t,k,r}\right|$ is the area of the detection box. $\left|b_{t,k,r}\cap b_{t,k,u}\right|$ is the overlap area between the two detection boxes. A larger $o_{t,k,r}$ indicates more overlap between this object and other objects in the image. We then average the values over all detected objects in the five views:

\begin{equation}
O_t=
\frac{
\sum_{k=1}^{5}
\sum_{r=1}^{m_{t,k}}
o_{t,k,r}
}{
\sum_{k=1}^{5}m_{t,k}
}.
\label{eq:overlap_score}
\end{equation}
If no object is detected in any of the five views, we set $O_t=0$ in real practice.

$V_t$ describes the environmental differences across viewing directions. We first calculate the average number of detected objects over the five views:

\begin{equation}
\bar m_t=\frac{1}{5}\sum_{k=1}^{5}m_{t,k},
\label{eq:mean_count}
\end{equation}
and then calculate the standard deviation:

\begin{equation}
V_t=
\sqrt{
\frac{1}{5}
\sum_{k=1}^{5}
\left(m_{t,k}-\bar m_t\right)^2
}.
\label{eq:view_variation}
\end{equation}
Here, $m_{t,k}$ is the number of objects detected in view $k$ at navigation decision step $t$. $\bar m_t$ is the average object count over the five views. $V_t$ measures the variation in object counts across views. When the five views contain similar numbers of objects, $V_t$ is small. This indicates that the objects are distributed relatively evenly across different directions. When the object counts differ greatly across views, $V_t$ increases. This indicates clear differences in environmental complexity across flight directions.

$L_t$ describes objects that occupy a large area in the field of view. For each detection box, the system calculates the ratio of its area to the full image area. A detection is classified as a large object when this ratio is at least $3\%$. Let $a_{t,k}$ be the number of large objects in view $k$. Then,

\begin{equation}
L_t=
\max_{k\in\{1,\ldots,5\}}
a_{t,k}.
\label{eq:large_object}
\end{equation}
We use the maximum rather than the average to preserve information from locally complex directions. Even when the other views are relatively open, $L_t$ increases if one view contains many objects with large visual occupancy. This increases the estimated complexity of the current scene.



\begin{table}[t]

\caption{Complexity-guided adaptive adjustment strategy. The reasoning configuration specifies parallel candidates and serial refinement depth, with speed limits in m/s.}
\label{tab:strategy}
\centering

\footnotesize

\begingroup
\setlength{\tabcolsep}{0pt}

\begin{tabular}{
@{}
>{\centering\arraybackslash}m{0.22\columnwidth}
>{\centering\arraybackslash}m{0.22\columnwidth}
>{\centering\arraybackslash}m{0.30\columnwidth}
>{\centering\arraybackslash}m{0.12\columnwidth}
>{\centering\arraybackslash}m{0.14\columnwidth}
@{}
}
\toprule

\shortstack[c]{
\textbf{Complexity}\\
\textbf{Range}
}
&
\shortstack[c]{
\textbf{Complexity}\\
\textbf{Level}
}
&
\shortstack[c]{
\textbf{Reasoning}\\
\textbf{Configuration}
}
&
\shortstack[c]{
\textbf{VLM}\\
\textbf{Calls}
}
&
\shortstack[c]{
\textbf{Speed}\\
\textbf{Limit}
}
\\

\midrule

$[0.0, 0.2)$ & L1 & $1 \times 1$ & 1 & 3.0 \\
$[0.2, 0.4)$ & L2 & $2 \times 1$ & 2 & 2.5 \\
$[0.4, 0.6)$ & L3 & $3 \times 1$ & 3 & 2.0 \\
$[0.6, 0.8)$ & L4 & $2 \times 2$ & 4 & 1.5 \\
$[0.8, 1.0]$ & L5 & $3 \times 2$ & 6 & 1.0 \\

\bottomrule
\end{tabular}

\endgroup

\end{table}



\begin{table*}[t]
\caption{Navigation performance comparison on the Test Seen (TS), Unseen Object (UO), and Unseen Map (UM) test sets. We report Navigation Error (NE), Success Rate (SR), Oracle Success Rate (OSR), and Success weighted by Path Length (SPL). Lower NE indicates better performance, while higher SR, OSR, and SPL indicate better performance.}
\label{tab:main_results}

\centering
\footnotesize
\begingroup
\setlength{\tabcolsep}{0pt}

\begin{tabular}{
@{}
>{\raggedright\arraybackslash}m{0.20\textwidth}
*{12}{>{\centering\arraybackslash}m{0.06666\textwidth}}
@{}
}
\toprule

\multirow[c]{2}{*}{\textbf{Method}}
& \multicolumn{4}{c}{\textbf{TS}}
& \multicolumn{4}{c}{\textbf{UO}}
& \multicolumn{4}{c}{\textbf{UM}}
\\

\cmidrule(lr){2-5}
\cmidrule(lr){6-9}
\cmidrule(lr){10-13}

& \textbf{NE}
& \textbf{SR}
& \textbf{OSR}
& \textbf{SPL}
& \textbf{NE}
& \textbf{SR}
& \textbf{OSR}
& \textbf{SPL}
& \textbf{NE}
& \textbf{SR}
& \textbf{OSR}
& \textbf{SPL}
\\

\midrule

Random
& 222.20 & 0.14 & 0.21 & 0.07
& 260.14 & 0.16 & 0.16 & 0.16
& 202.98 & 0.00 & 0.00 & 0.00
\\

Fixed Action
& 188.61 & 2.27 & 8.16 & 1.40
& 212.84 & 3.66 & 9.54 & 2.16
& 180.47 & 0.52 & 2.61 & 0.39
\\

CMA
& 135.73 & 8.37 & 18.72 & 7.90
& 155.79 & 9.06 & 16.06 & 8.68
& 141.68 & 2.30 & 10.02 & 2.16
\\

TravelUAV
& 110.99 & 22.94 & 44.92 & 19.50
& 124.79 & 24.48 & 41.49 & 21.53
& 143.08 & 5.32 & 15.45 & 4.61
\\

\mbox{TravelUAV\_TTS}
& 106.32 & 24.96 & 47.39 & 20.93
& 121.11 & 25.76 & 43.08 & 22.66
& 135.58 & 6.26 & 16.81 & 5.26
\\

NavFoM
& 93.05 & 29.17 & 49.24 & 25.03
& 108.04 & 29.83 & 47.99 & 27.20
& 125.10 & 6.30 & 18.95 & 5.68
\\

NeuroKalman
& 71.56
& 25.86
& 58.73
& 22.43
& 71.01
& 32.48
& 60.82
& 28.50
& \cellcolor{bestgreen}\textbf{100.32}
& 8.34
& \cellcolor{bestgreen}\textbf{34.15}
& 7.12
\\

LongFly
& \cellcolor{secondgreen}60.02
& \cellcolor{secondgreen}36.39
& \cellcolor{bestgreen}\textbf{65.87}
& 31.07
& \cellcolor{bestgreen}\textbf{66.74}
& \cellcolor{bestgreen}\textbf{43.87}
& \cellcolor{secondgreen}64.56
& \cellcolor{bestgreen}\textbf{38.39}
& \cellcolor{secondgreen}108.32
& \cellcolor{secondgreen}11.27
& \cellcolor{secondgreen}30.27
& \cellcolor{secondgreen}9.32
\\

\midrule

Thunderbird w/o OVL
& 64.61
& 35.97
& 59.59
& \cellcolor{secondgreen}32.66
& 72.69
& 37.68
& 61.21
& 35.59
& 121.41
& 10.02
& 23.59
& 8.92
\\

Thunderbird
& \cellcolor{bestgreen}\textbf{58.28}
& \cellcolor{bestgreen}\textbf{37.73}
& \cellcolor{secondgreen}62.55
& \cellcolor{bestgreen}\textbf{34.27}
& \cellcolor{secondgreen}70.12
& \cellcolor{secondgreen}40.38
& \cellcolor{bestgreen}\textbf{65.18}
& \cellcolor{secondgreen}38.15
& 115.67
& \cellcolor{bestgreen}\textbf{11.48}
& 26.10
& \cellcolor{bestgreen}\textbf{10.23}
\\

\bottomrule
\end{tabular}

\endgroup

 \end{table*}


The three components have different value ranges. We first collect the distributions of $O_t$, $V_t$, and $L_t$ over a large set of multi-view images. We then determine a normalization reference value for each component based on its typical range. Each component is divided by its reference value, and the result is clipped to $[0,1]$:

\begin{equation}
\begin{array}{c}
\displaystyle
\hat O_t=\min\left(\frac{O_t}{0.7},1\right),\quad
\hat V_t=\min\left(\frac{V_t}{10.0},1\right),\\
\displaystyle
\hat L_t=\min\left(\frac{L_t}{6.0},1\right).
\end{array}
\label{eq:normalization}
\end{equation}
Here, $0.7$, $10.0$, and $6.0$ are the normalization reference values for $O_t$, $V_t$, and $L_t$. These values are obtained from statistics over the multi-view image data. The final OVL scene complexity score is defined as

\begin{equation}
C_t=
0.60\hat O_t+
0.30\hat V_t+
0.10\hat L_t.
\label{eq:ovl_score}
\end{equation}


$O_t$ has the highest weight. It mainly reflects crowding and occlusion in the visual scene. $V_t$ describes environmental differences across flight directions. $L_t$ reflects significant spatial occupancy in the local field of view. The final score satisfies $C_t\in[0,1]$. A larger value indicates a more crowded visual scene and greater differences across directions. It also indicates greater difficulty for high-level navigation decision-making and local flight control.

\subsubsection{Complexity-guided scheduling}

Thunderbird uniformly partitions the normalized complexity score into five levels, from L1 to L5, and jointly adjusts the VLM reasoning budget and flight speed. As scene complexity increases, the system uses different combinations of parallel candidate generation and serial refinement to increase the overall reasoning budget. As shown in Table~\ref{tab:strategy}, the reasoning configuration is represented as the number of parallel candidates multiplied by the serial refinement depth. The flight speed limit is measured in meters per second ($\mathrm{m/s}$). Consequently, the number of VLM calls increases from 1 to 6, while the flight speed limit decreases from 3.0 to 1.0 m/s.


A smaller reasoning budget and a higher speed limit reduce inference and execution overhead in simple scenes. In complex scenes, a larger reasoning budget provides stronger decision support, while a lower speed limit allows more time for local replanning and control correction. This mechanism enables an adaptive balance among navigation efficiency, decision reliability, and flight safety.

\section{Experiments}
\subsection{Experimental setup}
We conduct closed-loop UAV-VLN experiments on the AirSim \cite{shah2018airsim} simulation platform using the TravelUAV dataset \cite{wang2025traveluav}. The evaluation includes the Test Seen (TS), Unseen Object (UO), and Unseen Map (UM) test sets \cite{wang2025traveluav}. Thunderbird directly uses the publicly released pretrained model \cite{wang2025traveluav} without additional training or parameter fine-tuning. For each navigation task, the UAV starts from a given initial position. It continuously generates intermediate waypoints from the instruction and multi-view images. The UAV then executes the flight until it reaches the target or meets a task termination condition. OVL parameters are selected on a development subset of the TravelUAV training split and fixed before evaluation on TS, UO, and UM.

We evaluate the system in terms of navigation performance and runtime efficiency. Navigation performance is measured using Navigation Error (NE), Success Rate (SR), Oracle Success Rate (OSR), and Success weighted by Path Length (SPL). Runtime efficiency is measured using Flight Speed, Flight Time, VLM Time, and Task Time. Flight Speed is measured in meters per second ($\mathrm{m/s}$), while Flight Time, VLM Time, and Task Time are measured in seconds ($\mathrm{s}$).

\subsection{Main results}

We compare Thunderbird with conventional baselines, representative UAV-VLN methods, and recent approaches, including TravelUAV\_TTS \cite{cheng2026tts}, NavFoM \cite{zhang2025embodied}, NeuroKalman \cite{tang2026mitigating}, and LongFly \cite{jiang2025longfly}, with the results reported in Table~\ref{tab:main_results}. We use TravelUAV\_TTS as the baseline because it adopts the same pretrained navigation model while increasing VLM calls through test-time scaling. Thunderbird consistently outperforms this baseline on the TS, UO, and UM test sets,  supporting the effectiveness of the proposed fast--slow framework.

Thunderbird also remains competitive with stronger recent methods. Among the compared methods, it achieves the best NE, SR, and SPL on TS, the highest OSR on UO with an SPL close to the best result, and the highest SR and SPL on UM. More importantly, it maintains strong navigation performance while improving flight speed and reducing inference overhead.

Comparing Thunderbird w/o OVL with the complete model shows that OVL further improves NE, SR, OSR, and SPL across all three test sets. This indicates that jointly adapting the VLM reasoning budget and flight speed to scene complexity improves navigation stability and reliability beyond the fast--slow framework alone.

\subsection{Efficiency analysis}

\begin{table}[t]
\caption{Runtime efficiency comparison on the successful tasks of the TS test set.} 
\vspace{-0.3cm}
\label{tab:efficiency}
\centering
\footnotesize
\begingroup
\setlength{\tabcolsep}{0pt}

\begin{tabular}{
@{}
>{\raggedright\arraybackslash}m{0.38\columnwidth}
>{\centering\arraybackslash}m{0.13\columnwidth}
>{\centering\arraybackslash}m{0.15\columnwidth}
>{\centering\arraybackslash}m{0.15\columnwidth}
>{\centering\arraybackslash}m{0.19\columnwidth}
@{}
}
\toprule

\textbf{Method}
&
\shortstack[c]{
\textbf{Flight}\\
\textbf{Speed}
}
&
\shortstack[c]{
\textbf{Flight}\\
\textbf{Time}
}
&
\shortstack[c]{
\textbf{VLM}\\
\textbf{Time}
}
&
\shortstack[c]{
\textbf{Task}\\
\textbf{Time}
}
\\

\midrule

TravelUAV
& 0.78
& 353.24
& \cellcolor{secondgreen}47.78
& 1812.38
\\

\mbox{TravelUAV\_TTS}
& 0.79
& 339.30
& 290.51
& 2044.92
\\

\mbox{Thunderbird w/o OVL}
& \cellcolor{bestgreen}\textbf{2.26}
& \cellcolor{bestgreen}\textbf{107.61}
& \cellcolor{bestgreen}\textbf{40.43}
& \cellcolor{bestgreen}\textbf{753.31}
\\

Thunderbird
& \cellcolor{secondgreen}2.03
& \cellcolor{secondgreen}118.02
& 147.14
& \cellcolor{secondgreen}882.17
\\

\bottomrule
\end{tabular}

\endgroup
\vspace{-2em}
\end{table}


While maintaining competitive navigation performance, we further evaluate the runtime efficiency of Thunderbird in flight execution and model inference. All methods are evaluated on all scenes in the TS test set. However, the efficiency metrics are computed only over the set of tasks successfully completed by all methods. This reduces interference from repeated wandering, ineffective flight, or timeout termination in failed tasks. It therefore ensures a fair comparison across different methods. The results are shown in Table~\ref{tab:efficiency}.

Compared with TravelUAV\_TTS \cite{cheng2026tts}, Thunderbird increases the average flight speed from 0.79 m/s to 2.03 m/s. It also reduces Flight Time, VLM Time, and Task Time by 65.2\%, 49.4\%, and 56.9\%, respectively. These improvements mainly come from continuous trajectory execution, on-demand allocation of the VLM reasoning budget, and a more efficient observation and decision-making process. Together, these designs reduce the redundant overhead caused by fixed test-time scaling and frequent system interactions.


Thunderbird w/o OVL achieves higher baseline runtime efficiency. After adding OVL, the system increases the VLM reasoning budget and appropriately lowers the flight speed in complex scenes. 
Compared with Thunderbird w/o OVL, the complete model uses more VLM Time and slightly lowers the flight speed, while improving all navigation metrics across TS, UO, and UM. This result is consistent with the intended behavior of OVL: instead of maximizing raw execution speed, it selectively spends additional reasoning effort to improve navigation performance in complex states. Despite the added overhead, Thunderbird's Task Time remains substantially lower than those of TravelUAV \cite{wang2025traveluav} and TravelUAV\_TTS, indicating a favorable balance between navigation performance and runtime efficiency.

\subsection{Ablation of OVL components}

\begin{table}[t]
\caption{Ablation of the OVL components on the TS test set. Lower NE is better, while higher SR, OSR, and SPL are better.} 
\vspace{-0.2cm}
\label{tab:ovl_ablation}
\centering
\footnotesize
\begingroup
\setlength{\tabcolsep}{0pt}

\begin{tabular}{
@{}
>{\raggedright\arraybackslash}m{0.40\columnwidth}
>{\centering\arraybackslash}m{0.15\columnwidth}
>{\centering\arraybackslash}m{0.15\columnwidth}
>{\centering\arraybackslash}m{0.15\columnwidth}
>{\centering\arraybackslash}m{0.15\columnwidth}
@{}
}
\toprule

\textbf{Variant}
& \textbf{NE}
& \textbf{SR}
& \textbf{OSR}
& \textbf{SPL}
\\

\midrule

\mbox{Thunderbird w/o OVL}
& 64.61
& 35.97
& 59.59
& 32.66
\\

w/o O
& 63.52
& 36.18
& 60.16
& 32.98
\\

w/o V
& \cellcolor{secondgreen}60.45
& 36.53
& \cellcolor{secondgreen}61.21
& 33.14
\\

w/o L
& 60.76
& \cellcolor{secondgreen}37.30
& 60.72
& \cellcolor{secondgreen}34.06
\\

Thunderbird
& \cellcolor{bestgreen}\textbf{58.28}
& \cellcolor{bestgreen}\textbf{37.73}
& \cellcolor{bestgreen}\textbf{62.55}
& \cellcolor{bestgreen}\textbf{34.27}
\\

\bottomrule
\end{tabular}

\endgroup

 \end{table}


To analyze the contribution of each scene complexity component in OVL, we separately remove $O_t$, View Count Variation $V_t$, and Large Object Count $L_t$ on the TS test set. For each ablation variant, the weights of the remaining components are proportionally renormalized to sum to one. We compare these with Thunderbird w/o OVL and the complete Thunderbird method. The results are shown in Table~\ref{tab:ovl_ablation}.

Compared with Thunderbird w/o OVL, introducing any scene complexity component improves navigation performance. The complete OVL achieves the best NE, SR, OSR, and SPL. Removing $O_t$ causes the largest overall performance drop. This indicates that $O_t$ is an important factor for estimating scene complexity. Removing $V_t$ or $L_t$ also leads to different degrees of performance degradation. This shows that variation across views and the presence of large objects provide complementary scene complexity information. These results verify the effectiveness of all three components and the necessity of using them together.

\subsection{Weight analysis of OVL}

\begin{figure}[t]
    \centering
    \includegraphics[width=0.9\linewidth]{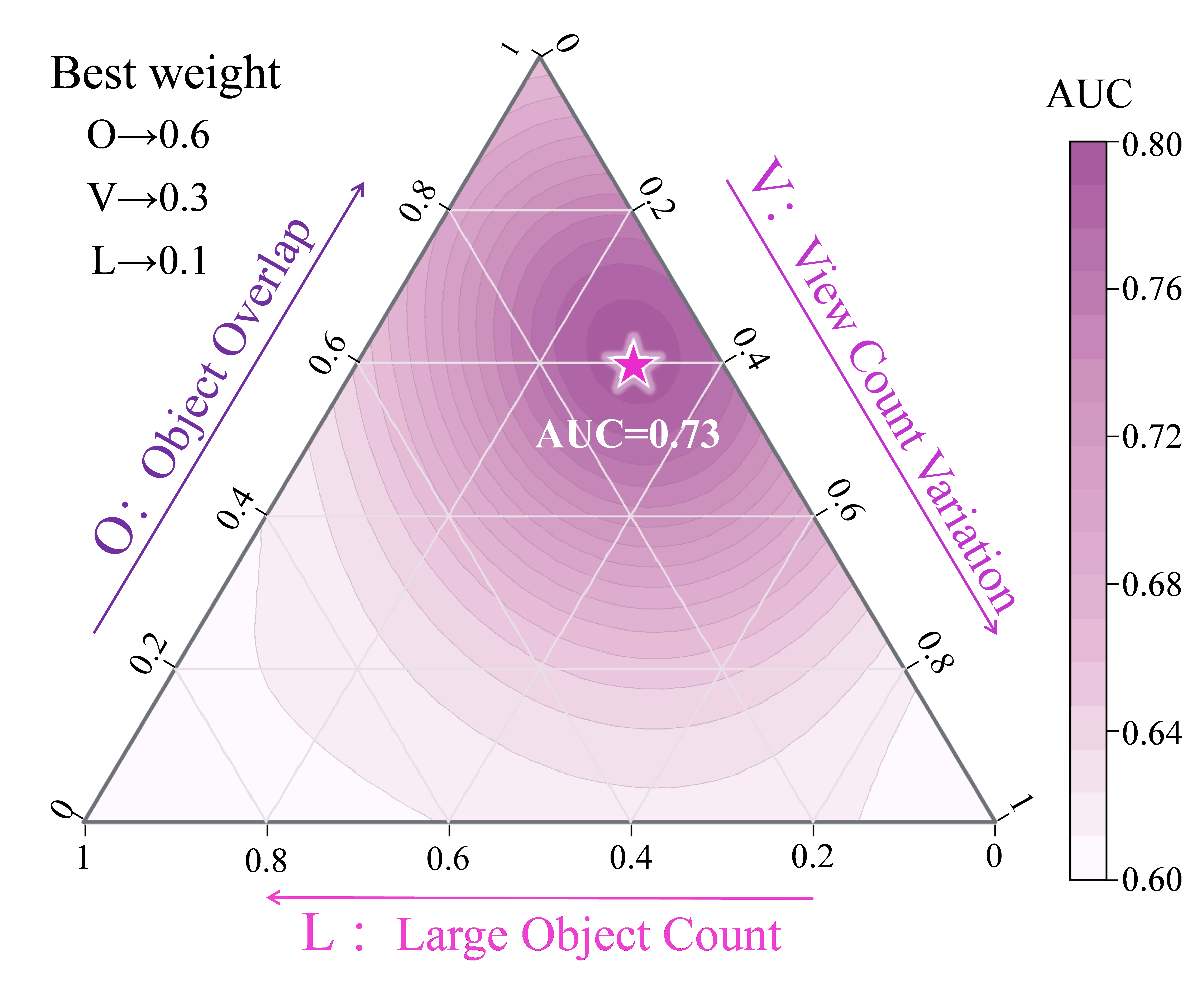}
    \vspace{-1em}
    \caption{AUC of different OVL weight combinations on the development subset sampled from the TravelUAV training split.}
    \label{fig:auc}
    \vspace{-1.3em}
\end{figure}

\begin{figure*}[t]
    \centering
    \includegraphics[width=1\textwidth]{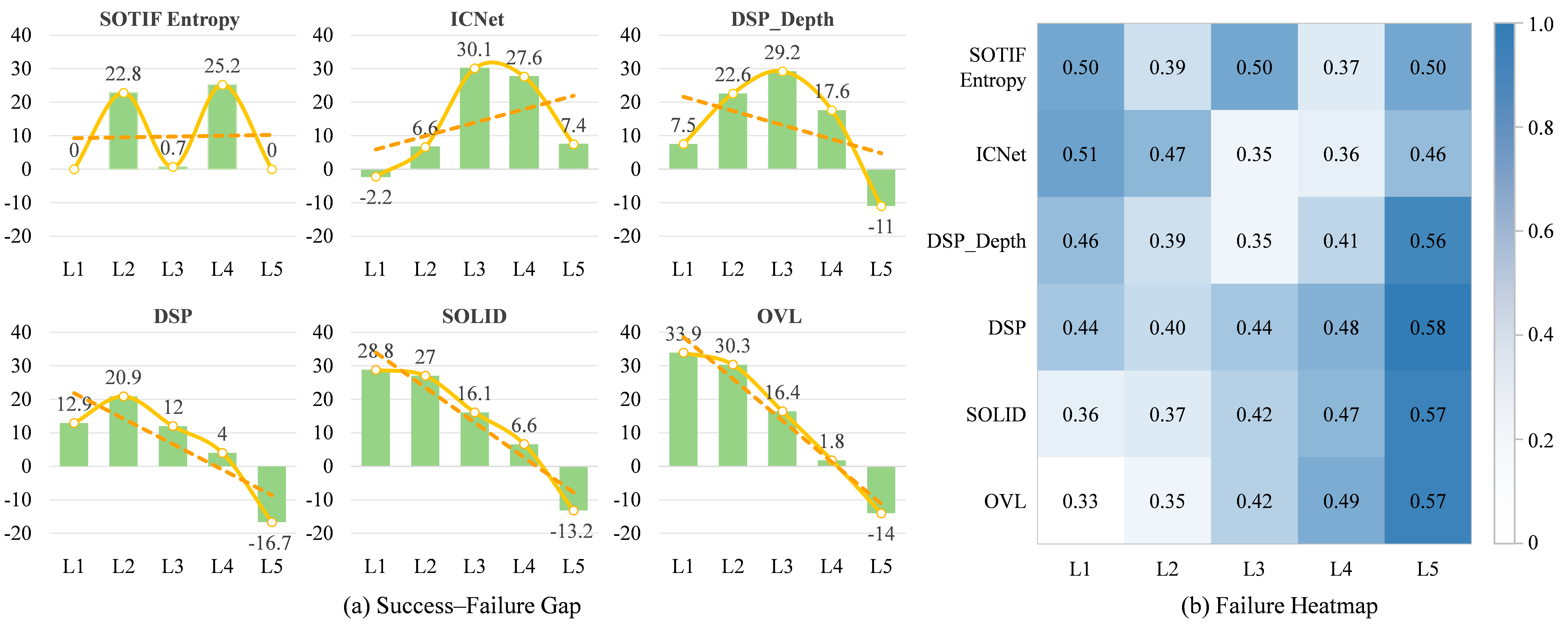}
    \vspace{-0.7cm}
    \caption{Comparison of scene complexity metrics on the TS test set. (a) Difference between the success rate and failure rate within each complexity level. (b) Failure rate within each complexity level from L1 to L5.}
    \label{fig:complexity_rate}
    \vspace{-1em}
\end{figure*}

To determine the weights of the three OVL components, we construct a development subset using multi-view observations sampled exclusively from the TravelUAV training split. This subset does not overlap with the TS, UO, or UM evaluation sets. We evaluate different weight combinations on the development subset and use AUC as the selection criterion. Fig.~\ref{fig:auc} shows the AUC results under different weight configurations.

When the weights of $O_t$, $V_t$, and $L_t$ are set to 0.6, 0.3, and 0.1, respectively, OVL achieves the highest AUC of 0.73. This result indicates that $O_t$ is the main factor for estimating scene complexity. $V_t$ provides important complementary information, while $L_t$ further describes local visual occupancy.

\subsection{Scene complexity metric comparison}

\subsubsection{Comparison of success and failure distributions}

To evaluate OVL, we compare it with SOTIF Entropy \cite{24}, ICNet \cite{25}, DSP \cite{26}, SOLID \cite{law2024labelfree}, and DSP\_Depth, which extends DSP with depth-gradient information. We compute each metric on all TS scenes and divide the observation frames into five complexity levels according to their scores. For each complexity level, we calculate the failure rate as the proportion of frames associated with failed tasks among all frames assigned to that level. Fig.~\ref{fig:complexity_rate}(a) shows the difference between the success rate and failure rate within each complexity level, while Fig.~\ref{fig:complexity_rate}(b) shows the failure rate within each level. A reliable complexity metric should exhibit a decreasing trend in the former and an increasing trend in the latter from L1 to L5.

OVL shows the clearest monotonic trends. Other metrics show smaller changes or fluctuations across adjacent levels. These results indicate that OVL more effectively assigns observations associated with successful navigation to lower complexity levels and observations associated with a higher risk of navigation failure to higher complexity levels.

\subsubsection{Correlation analysis}

\begin{table}[t]
\caption{Correlation analysis between scene complexity metrics and navigation outcomes on the TS scenes.}
\vspace{-0.2cm}
\label{tab:complexity_method_comparison}
\centering
\footnotesize
\begingroup
\setlength{\tabcolsep}{0pt}

\begin{tabular}{
@{}
>{\raggedright\arraybackslash}m{0.28\columnwidth}
>{\centering\arraybackslash}m{0.17\columnwidth}
>{\centering\arraybackslash}m{0.17\columnwidth}
>{\centering\arraybackslash}m{0.17\columnwidth}
>{\centering\arraybackslash}m{0.21\columnwidth}
@{}
}
\toprule

\textbf{Method}
& \textbf{AUC}
& \textbf{PCC}
& \textbf{SRCC}
& \textbf{Hedges' $g$}
\\

\midrule

SOTIF Entropy
& 0.40
& $-0.09$
& $-0.17$
& $-0.18$
\\

ICNet
& 0.43
& $-0.11$
& $-0.12$
& $-0.22$
\\

DSP\_Depth
& 0.46
& $-0.05$
& $-0.07$
& $-0.10$
\\

DSP
& 0.50
& 0.01
& 0.00
& 0.02
\\

SOLID
& \cellcolor{secondgreen}0.68
& \cellcolor{secondgreen}0.33
& \cellcolor{secondgreen}0.32
& \cellcolor{secondgreen}0.70
\\

OVL
& \cellcolor{bestgreen}\textbf{0.71}
& \cellcolor{bestgreen}\textbf{0.37}
& \cellcolor{bestgreen}\textbf{0.37}
& \cellcolor{bestgreen}\textbf{0.78}
\\

\bottomrule
\end{tabular}

\endgroup

\vspace{-2em}
\end{table}

To quantitatively analyze the relationship between scene complexity metrics and navigation success or failure, we associate the complexity score of each observation frame with the final result of its corresponding task across all scenes in the TS test set. AUC measures the ability of the complexity score to distinguish successful-task frames from failed-task frames. Pearson $r$ (PCC) and Spearman $\rho$ (SRCC) measure the linear correlation and rank correlation between the complexity score and the navigation outcome, respectively. Hedges' $g$ measures the difference between the complexity-score distributions of the two types of observation frames.

As shown in Table~\ref{tab:complexity_method_comparison}, OVL achieves the best results on all four metrics. This indicates that its complexity scores are more consistent with actual navigation success and failure. Compared with the other metrics, OVL shows the strongest association with final task outcomes. It assigns higher complexity scores to observations that are more likely to lead to navigation failure. SOLID achieves the second-best results, while the other metrics show relatively weaker ability to distinguish scene complexity and weaker correlations with the actual navigation outcomes.




\section{Conclusion}

This paper proposes Thunderbird, a collaborative framework with fast and slow systems for UAV-VLN with scene complexity awareness. The slow system performs language-guided high-level navigation reasoning, while the fast system performs low-level motion planning to convert the intermediate waypoint into a continuous, safe, and executable flight trajectory. To handle scenes with different complexity levels during flight, we further design the OVL metric to dynamically adjust the VLM reasoning budget and UAV flight speed. Experimental results show that Thunderbird maintains competitive navigation performance across different test settings. It also substantially increases flight speed and reduces VLM inference overhead and time cost. Overall, allocating the VLM reasoning budget on demand and adjusting the flight strategy according to scene complexity provide a feasible solution for building efficient and practical UAV-VLN systems. By coordinating fast and slow systems, Thunderbird balances navigation reliability and computational efficiency. Looking ahead, we hope this work encourages greater attention to navigation speed and computational efficiency, which are critical for deploying embodied AI systems in real-world environments.

\section*{LLM Usage Statement}

We used ChatGPT to assist with language polishing, LaTeX formatting, and other related tasks during the preparation of this paper. The authors reviewed and verified the AI-assisted content to ensure its accuracy and consistency. The authors take full responsibility for the final manuscript.

\bibliography{aaai2027}


\end{document}